\documentclass[runningheads]{llncs}
\usepackage[T1]{fontenc}
\usepackage{graphicx}
\usepackage{amsmath,amssymb}
\usepackage{booktabs}
\usepackage{placeins}

\usepackage{xcolor}
\usepackage{subcaption}
\usepackage{booktabs}

\usepackage{siunitx}
\usepackage{microtype}

\usepackage{acronym}

\usepackage[hyphens]{url}
\usepackage[pagebackref=true,breaklinks=true]{hyperref}
\hypersetup{
     colorlinks,
     linkcolor={red!75!black},
     citecolor={blue!75!black},
     urlcolor={blue!75!black},
}
\usepackage[capitalise]{cleveref}

\usepackage[inline]{enumitem}
\setlist*[enumerate]{label=(\arabic*)}

\usepackage{xspace}
\makeatletter
\DeclareRobustCommand\onedot{\futurelet\@let@token\@onedot}
\newcommand{\@onedot}{\ifx\@let@token.\else.\null\fi\xspace}
\makeatother

\newacro{cnn}[CNN]{Convolutional Neural Network}
\newacro{dnn}[DNN]{Deep Neural Network}

\newcommand{\osTop}{\textsc{OS-Top1}\xspace}
\newcommand{\knownTop}{\textsc{Known-Top1}\xspace}
\usepackage{microtype}
\begin{document}
\title{Cross-Dataset Transfer in Open-Set Writer Identification: From Hand-Drawn Circles to Handwritten Pages}

\titlerunning{From Hand-Drawn Circles to Handwritten Pages}

\author{Md Raihan\orcidID{0000-0001-5955-5033} \and
Thomas Gorges\orcidID{0009-0007-0573-0992} \and \\
Lukas Hüttner\orcidID{0009-0001-0231-7517} \and \\
Vincent Christlein\orcidID{0000-0003-0455-3799}}

\authorrunning{M. Raihan et al.}

\institute{Pattern Recognition Lab, Friedrich-Alexander-Universität Erlangen-Nürnberg, Germany\\
\email{\{md.raihan,thomas.gorges,lukas.huettner,vincent.christlein\}@fau.de}}

\maketitle              % typeset the header of the contribution
\begin{abstract}

Open-set writer identification requires assigning samples from known writers to
their identities while rejecting samples from unseen writers. Most
writer-identification benchmarks evaluate this problem on full handwritten
pages, where each sample contains rich textual context. The ICDAR 2026 CircleID
competition instead asks the model to identify writers from a single hand-drawn
circle, making writer-specific cues sparse and out-of-distribution rejection
the primary objective. We propose a competitive CircleID pipeline based on
DINOv2, LoRA, NetVLAD, and multi-prototype ArcFace with cluster-level open-set
rejection. In a post-competition evaluation, the pipeline reaches 65.166\,\%
top-1 accuracy on the private writer-identification leaderboard, surpassing the
published winning score of 64.801\,\%. Rather than proposing a new
writer-identification architecture, we analyze which components of this
competitive CircleID pipeline transfer from isolated circles to full
handwritten pages. To enable this analysis, we reconstruct CircleID-style
open-set protocols for CVL and Historical-WI using Known, Pseudo-unknown, and
Unknown writer pools, creating an open-set classification setting distinct from
prior closed-set retrieval protocols. Our experiments show that the
representation-learning components transfer more reliably than the
CircleID-specific rejection rule. While the DINOv2 + LoRA + NetVLAD + ArcFace
backbone remains effective on page-level data, the CircleID cluster-based OOD
rule drops by 11.4 percentage points on CVL and 5.2 percentage points on
Historical-WI relative to the best rejection rule on each dataset because
page-level protocols provide only one test sample per known writer. A joint
train-and-test clustering rule achieves 74.67\,\% open-set top-1 accuracy on
CVL with a three-seed ensemble, while multi-prototype Mahalanobis rejection
performs best on Historical-WI at 54.13\,\%. These results show that
representation learning transfers robustly across datasets, whereas effective
open-set rejection depends strongly on per-writer test-sample density.


\end{abstract}

\section{Introduction}

Writer identification asks whether two handwritten samples were written by the same person.
In practical settings, this problem is typically not a closed-set task: documents may originate from writers absent during training.
Hence, a system must recognize known writers while rejecting unknown ones.
This places writer identification in a broader setting of open-set recognition~\cite{scheirer2013openset,bendale2016openmax}, which is relevant for historical collections and forensic analysis.

%Writer identification has a long history in document analysis, from
%forensic attribution to historical manuscript scholarship. Most
%established benchmarks operate at the level of a full page, a
%paragraph, or a few text lines, giving the model substantial textual
%context.

Established writer-identification benchmarks typically evaluate full pages, paragraphs, or text-line crops in a closed-set scenario.
Datasets, such as CVL~\cite{cvl2013} and Historical-WI (HWI)~\cite{hwi2017}, provide rich page-level information, including stroke texture and character shapes.
Previous writer identification and retrieval systems typically utilize hand-crafted descriptors, CNN features, VLAD/GMM-style aggregation, and retrieval-based evaluation protocols~\cite{fiel2013fisher,christlein2017gmm,christlein2017unsup}.
In these datasets, each writer typically contributes a small number of pages (3--5).

The ICDAR~2026 CircleID competition takes the opposite extreme~\cite{circleid2026}. 
Instead of full handwritten pages, each input is a single hand-drawn circle.
CircleID removes information-rich content and evaluates writer identification from a minimalistic geometric shape.
Although each individual sample contains few writer-specific cues, CircleID provides many samples per writer.
This makes cluster-based open-set rejection attractive, since dense embedding clouds can be constructed.
This raises an important question: do methods that work well for dense primitive-level data still work for sparse page-level writer identification?

%and the model has to decide which of  44  known writers produced it or, in the open-set portion of the task, flag the sample as belonging to an unseen writer and output $-1$. 
%The dataset contains 46{,}155 images from 66 writers in total (44  known and  22  unknown), with 113  teams (141  participants) making  1{,}737  submissions on the
%writer track~\cite{circleid2026}.

We study this question by decomposing a competitive CircleID writer identification pipeline into components that are potentially transferable and components that are specific to the circle setting.

The proposed CircleID system combines a frozen DINOv2 ViT-B/14
backbone~\cite{oquab2024dinov2}, LoRA adaptation~\cite{hu2022lora}, NetVLAD aggregation~\cite{arandjelovic2016netvlad}, a multi-prototype
ArcFace metric head~\cite{deng2019arcface}, and hard-negative mining~\cite{schroff2015facenet}, followed by cluster-level open-set rejection.
In a post-competition evaluation, our pipeline reaches 65.166\,\% top-1 accuracy on the private CircleID leaderboard, surpassing the published winning score of 64.801\,\%~\cite{circleid2026}.\footnote{Our competition day submission scored 47.02\,\% (rank 9 out of
113 teams). Continued development on the Kaggle leaderboard
after the competition deadline reached the 65.166\,\% configuration
described here.}
%\begin{figure}[t]
%  \centering
%  \includegraphics[width=\linewidth]{figures/overview.pdf}
%  \caption{Proposed system overview: a single transferable pipeline (DINOv2
%  ViT-B/14 + LoRA + NetVLAD + multi-prototype ArcFace) applied to
%  three input regimes. The shared backbone produces an
%  $L_2$-normalized $512$-d page embedding; an open-set rule then
%  assigns a Known writer or rejects to $-1$.}
%  \label{fig:overview}
%\end{figure}

The central question of this paper is therefore not only whether the representation transfers, but whether the open-set decision rules transfer.
A cluster-based rejection rule can be highly effective when each writer contributes many test samples, as in CircleID.
However, when working on page-level data, each writer may contribute only one test page, making the formation of reliable test-time clusters challenging.
The separation of the embedding mechanism from the rejection mechanism is therefore needed for understanding cross-dataset transfer.

To enable this comparison, we construct CircleID-style open-set classification protocols for CVL and HWI.
Each dataset is partitioned into Known, Pseudo-unknown writers used for validation-time calibration, and held-out Unknown writers.
This approach follows the three-group structure of CircleID~\cite{circleid2026}, but differs from the typical closed-set retrieval protocols reported for CVL and HWI~\cite{cvl2013,hwi2017,christlein2017unsup}.
Therefore, our reported scores should be interpreted as open-set classification results rather than direct replacements for prior retrieval mean Average Precision scores.

The primary contribution of this work is not a new architecture, but a systematic analysis of cross-dataset transfer in open-set writer identification. 
%To support this analysis, we make three contributions:
Our contributions are:
First, we propose a DINOv2 + LoRA + NetVLAD + multi-prototype ArcFace pipeline with cluster-level open-set rejection, exceeding the published CircleID writer-track winner in a post-competition setting.
Second, we introduce open-set classification protocols for CVL and HWI using Known, Pseudo-unknown, and Unknown writer pools.
Third, we show that the main transfer failure is not the representation backbone, but rather the sample-density assumption of the cluster-based writer-rejection rule.
%We emphasize that our contribution is analytical rather than architectural: we introduce no new components, but instead isolate which parts of a competitive pipeline survive a change of input regime, and explain mechanistically why the rest do not.
We emphasize that our contribution is analytical rather than architectural. Rather than proposing another writer-identification model, we isolate which components of a competitive CircleID pipeline transfer across datasets, introduce comparable open-set evaluation protocols for page-level datasets, and explain why the remaining components fail under different sampling regimes.
%controlled unknown-page ratios that
%differ from the retrieval-based evaluation of prior work. We provide a clean separation of the CircleID open-set pipeline into a transferable subset and four non-transferable
%components. We introduce an OOD rule, joint train+test
%agglomerative clustering that pools train and test embeddings
%before clustering and is the best OOD method on CVL by a margin
%($+8.7$~pp over per-writer MP-Mahalanobis). We document a clean negative result: the cluster-OOD K-sweep that drove our top CircleID
%score does not transfer to CVL or HWI, with a mechanical rather than methodological explanation. Finally, we report transfer numbers
%obtained with a three-seed ensemble: open-set top-$1$ accuracy (\osTop) of $\mathbf{74.67\,\%}$ on CVL and $\mathbf{54.13\,\%}$ on HWI.

%We note that direct comparison to prior CVL and HWI numbers is not
%possible because earlier work reports retrieval mean Average Precision
%under a closed-set protocol, while we propose an open-set classification
%protocol; we report our absolute numbers and leave a closed-set
%comparison to future work.

% =====================================================================
\section{Related Work}\label{sec:related}

Classical writer identification and retrieval methods relied on hand-crafted descriptors and explicit feature aggregation. Fisher vectors~\cite{fiel2013fisher}, GMM supervectors~\cite{christlein2017gmm}, and VLAD-style encodings~\cite{christlein2017unsup} formed strong early baselines for writer retrieval. Standard benchmarks such as CVL~\cite{cvl2013} and HWI~\cite{hwi2017} established page-level retrieval mAP as the dominant evaluation protocol.

Deep learning approaches replaced hand-crafted pipelines with learned representations extracted directly from document images~\cite{fiel2015cnn,christlein2018encoding}. NetVLAD~\cite{arandjelovic2016netvlad} introduced differentiable VLAD aggregation and inspired subsequent writer retrieval systems based on NetVLAD-style pooling, compact transformers, and attention-based aggregation~\cite{rasoulzadeh2022netvlad,ngo2021avlad,peer2022netmvlad,mattick2024aggregators}. Interpretable Writer Recognition via Vectors of Locally Aggregated Characters~\cite{raven26} further explored character-aware aggregation for interpretable writer retrieval.

Recent work increasingly explores self-supervised and transformer-based writer representations. DINOv2~\cite{oquab2024dinov2} learns robust visual features through large-scale self-supervised training, while self-supervised ViT pipelines have been adapted to writer retrieval~\cite{peer2022selfsupervised,raven2024ssvit,peer2024saghog}. LoRA~\cite{hu2022lora} further enables parameter-efficient adaptation of large pretrained backbones in low-data regimes.

Historical documents and Greek papyri introduce additional challenges due to degradation, sparse handwriting, and fragmentary content. Prior work addressed writer retrieval on papyri and historical fragments~\cite{peer2023featuremixing}, while KaiRacters~\cite{peer2024kairacters} explored character-level writer retrieval for Greek papyri using explicitly annotated character instances rather than generic local patches.

Our setting is also related to metric learning and open-set recognition. ArcFace~\cite{deng2019arcface} and triplet-based embedding learning~\cite{schroff2015facenet} optimize discriminative embedding spaces, while open-set recognition requires systems to both classify known samples and reject unseen classes~\cite{scheirer2013openset,bendale2016openmax}. Document Writer Analysis with Rejection for Historical Arabic Manuscripts~\cite{Fecker2014} specifically investigated rejection mechanisms for historical writer identification under unknown-writer conditions. Unlike standard closed-set writer retrieval benchmarks, CircleID~\cite{circleid2026} explicitly evaluates open-set writer identification with known and unseen writers.

\section{Datasets and Open-Set Protocol}\label{sec:data}
% =====================================================================

\begin{figure}[t]
  \centering
  \includegraphics[width=0.8\linewidth]{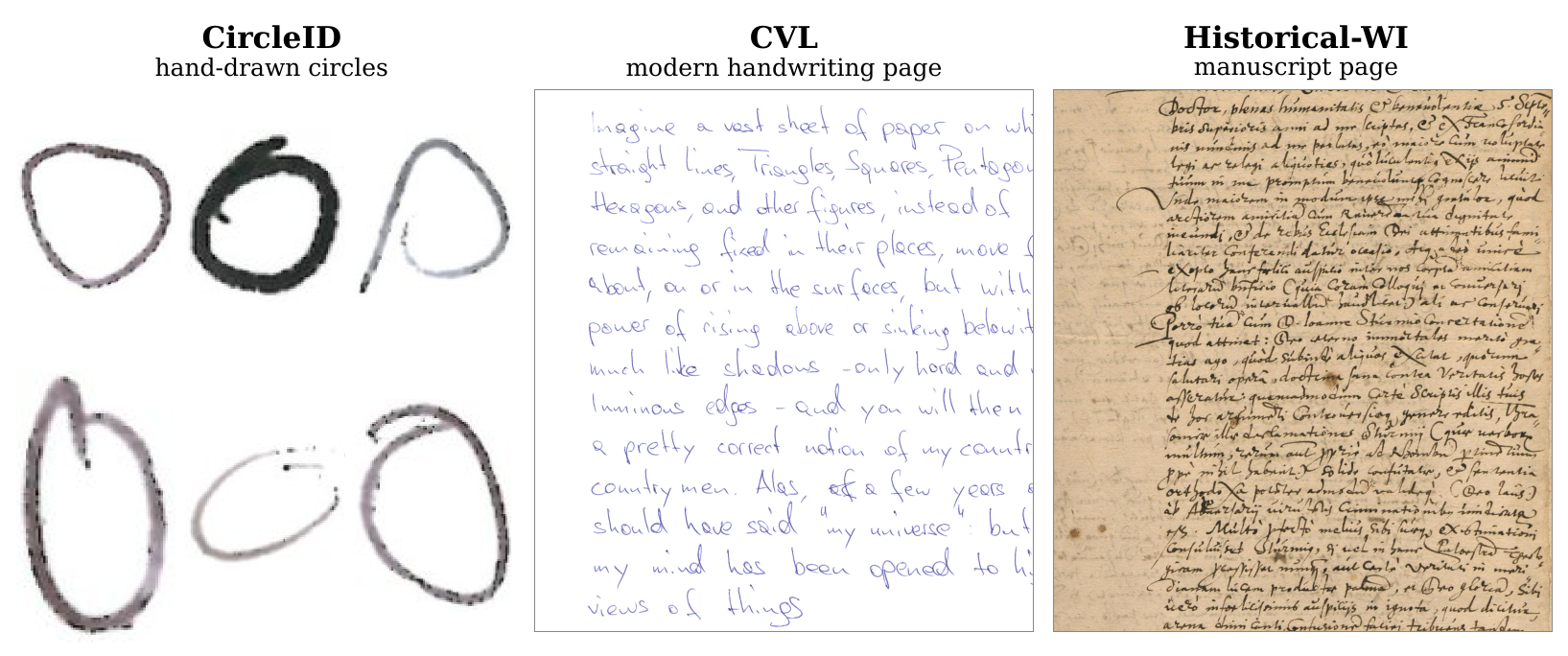}
  \caption{Sample inputs from the three datasets. CircleID: hand-drawn circles from different writers ($\sim$hundreds of samples per writer). CVL: a full page of modern Latin cursive. HWI: a color manuscript page shown for visualization; training and evaluation use the binarized ScriptNet version with light ink on black.}
  \label{fig:input_regimes}
\end{figure}
\Cref{fig:input_regimes} shows the three datasets used side by side.
CircleID~\cite{circleid2026} contains $46{,}155$ tightly cropped scanned images of hand-drawn circles, produced by $66$ writers using $8$ different pens. 
The competition defines an open-set writer identification task with \emph{Known}, \emph{Pseudo-unknown}, and \emph{Held-out Unknown} writers, described below.

CVL~\cite{cvl2013} contains modern Latin handwriting from $310$
writers, each contributing $5$ or $7$ pages of English and German
text. We use all $1{,}604$ pages from the cropped image distribution.

HWI~\cite{hwi2017} consists of full-page scans of historical documents from the ICDAR~2017 competition. 
The public distribution contains an official test partition with
$720$ writers and an official training partition with $394$ writers. 
We use the binarized version of the dataset.

\subsection{Three-Group Open-Set Protocol}
\label{sec:protocol}

The CircleID competition~\cite{circleid2026} distributes data in three
splits. The train set contains labeled training samples.
An additional training set contains samples from both known writers (with real
IDs) and unknown writers (with \texttt{writer\_id = -1}). 
The test set is the held-out evaluation set; the model
must output the correct writer ID for known writers and $-1$ for
unseen writers. This defines a three-group writer protocol.
\emph{Known} writers appear in the training set with real IDs;
the model trains on them and predicts their correct ID at evaluation.
\emph{Pseudo-unknown} writers appear with \texttt{writer\_id = -1}
in the additional training set and are available for OOD
exposure or threshold calibration. \emph{Held-out Unknown} writers
appear only in the test set, absent from training and
calibration; the model must predict $-1$.

\noindent We replicate this protocol on CVL and HWI.
\Cref{tab:dataset_summary} summarizes the resulting writer pool
sizes.

\begin{table}[t]
\centering
\caption{Per-dataset writer cohort sizes under the three-group
open-set protocol. The CircleID row totals $66$ unique writers
because one writer overlaps the Pseudo-unknown and Held-out pools
and is treated as Unknown at evaluation~\cite{circleid2026}. Patch denotes a $224\,\times\,224$ input crop.}
\label{tab:dataset_summary}
\small
\setlength{\tabcolsep}{5pt}
%\resizebox{\linewidth}{!}{%
\begin{tabular}{@{}lrrccc@{}}
\toprule
Dataset & Writers & Samples & Unit & Model input & Known / Pseudo / Unknown \\
\midrule
CircleID       & 66      & 46{,}155 & Circle & Circle                & \phantom{0}44 / \phantom{00}7 / \phantom{0}16 \\
CVL            & 310     & 1{,}604  & Page   & Patch & 269 / \phantom{0}14 / \phantom{0}27 \\
HWI  & 1{,}114 & 4{,}782  & Page   & Patch & 720 / 118 / 276 \\
\bottomrule
\end{tabular}%
%}
\end{table}

\subsection{Sample-Level Splits and Metrics}
\label{sec:sample_level}
For Known writers, samples are split three ways into train, validation, and test samples. 
Pseudo-unknown writers appear only in validation (with label $-1$) while Unknown writers appear only in test (with label $-1$). 
Known-writer identification is measured on held-out pages of writers seen during training, while open-set rejection is measured separately on never-seen writers.

The test set is the union of held-out Known-writer pages and all
Unknown-writer pages. 
\osTop is computed on the full mixed test set following the CircleID leaderboard protocol: a prediction is correct if it assigns the correct writer ID to a Known sample or $-1$ to an Unknown sample.
We additionally report Known-only top-$1$ (\knownTop) and unknown-rejection AUROC.

\subsection{Per-Dataset Splits}
\label{sec:dataset_splits}

Because CVL and HWI have different native structures, we construct
dataset-specific splits that preserve comparable open-set test
composition rather than imposing a uniform partitioning rule.

\textbf{CVL}: we use the $27$ seven-page writers as the Unknown pool,
exploiting an existing structural distinction in the dataset. From the
remaining $283$ five-page writers, $14$ are randomly held out as Pseudo-unknown, leaving $269$ Known. Each Known writer's
$5$ pages are split $3/1/1$ into train/validation/test. We treat this
$3/1/1$ allocation as a fixed low-shot enrollment--query operating point
rather than a tuned or optimal split, favoring enrollment over held-out
queries. Each writer's five pages are thus used exactly once, with
enrollment, validation, and query pages disjoint per writer.
The resulting split sizes are: train $807$, validation $269+70=339$, and test $269+189=458$.

\textbf{HWI}: the official ScriptNet test set ($720$ writers, $5$ pages each) serves as the Known pool, with each writer's pages
split $3/1/1$ (train/validation/test). The official ICDAR~2017 training set ($394$ writers)
is used for the Pseudo-unknown and Unknown pools: $118$ writers
($\sim 30\,\%$) are randomly selected as Pseudo-unknown, the remaining $276$ as Unknown. We use the larger ScriptNet
split as the Known pool because open-set classification requires
multiple pages per known writer during training, which the official
ICDAR training partition ($\sim 3$ pages per writer) does not reliably
provide. 
This re-purposing precludes direct comparison with the official
ScriptNet leaderboard, whose evaluation is closed-set retrieval mAP
rather than open-set classification.
The resulting split sizes are: train $2{,}160$, validation
$720+354=1{,}074$, and test $720+828=1{,}548$.

The share of unknown samples in the test set is $41\,\%$ on CVL ($189/458$) and $53\,\%$ on HWI ($828/1548$). This exceeds the unknown-writer share ($27/296$ for CVL, $276/996$ for HWI) because each Known writer contributes only one page to test. 
The remaining Known-writer pages are assigned to the train and validation splits, whereas each Unknown writer contributes all pages to the test set. 
Both ratios are comparable to CircleID's $42.81\,\%$ unknown-sample ratio in its final
test set ($2{,}528$ unseen out of $5{,}905$
samples~\cite{circleid2026}). 
This yields comparable open-set test compositions across the three
datasets.

% All split scripts are deterministic and use fixed seeds. We validate the splits by checking writer-pool disjointness, exact
% per-writer page counts, the absence of $-1$ labels in
% \texttt{train.csv}, the absence of duplicate image paths across CSV
% files, and dataset-specific structural constraints. All $38$ checks pass.

\section{The CircleID Pipeline}\label{sec:circleid}

This section describes our CircleID submission and its post-deadline evolution to the configuration that we transfer in \cref{sec:method}. It is important to understand which components contributed to the gain while \cref{sec:dropped} explains why many of these cannot be transferred to page-level data.

\subsection{Competition Submission}

Our submission ranked \textbf{9th of 113 teams} on the ICDAR~2026
CircleID private leaderboard with top-$1$ of $\mathbf{47.02\,\%}$.
The architecture pairs a frozen DINOv2 ViT-B/14 backbone ($768$-d
patch tokens) with LoRA adapters ($r{=}16$, $\alpha{=}32$) on the
last $6$ blocks (deeper $9$-block LoRA overfit). Patch tokens are
aggregated with NetVLAD~\cite{arandjelovic2016netvlad}
($K_{\rm VLAD}{=}64$, $k$-means initialized, ink-foreground tokens
only), concatenated with the CLS token, and projected to a $512$-d
$L_2$-normalized embedding. The training objective is
single-prototype ArcFace~\cite{deng2019arcface} on the $44$ known
writers (scale $s{=}30$, margin ramped $0 \to 0.3$ over $15$ epochs),
plus auxiliary pen-contrastive and pen-classification heads, a polar
branch, and outlier exposure on the additional-train unknowns.
Input crops are RGB at $224\,\times\,224$ with heavy augmentation to
bridge the scanner–pen domain gap (resolution rescale, morphological
erode/dilate, gamma jitter, JPEG artifacts, horizontal flip, rotation
$\pm 15^\circ$, brightness/contrast jitter).
The open-set decision is a fixed-ratio rank cut on \mbox{PCA-$64$}
Mahalanobis distances: per-writer means and a pooled Ledoit--Wolf
covariance~\cite{ledoit2004} are estimated on training embeddings,
and each test sample's score is its minimum distance to the $44$
prototypes. The farthest $70\,\%$ are rejected as $-1$, the nearest
$30\,\%$ labeled by their nearest prototype. This budget deliberately
exceeds the expected unknown share, since over-rejection empirically
improved OS-Top1. Training uses AdamW (weight decay $0.01$) with split
learning rates (LoRA $5 \times 10^{-5}$, heads $5 \times 10^{-4}$),
40 epochs, batch size $48$ with gradient accumulation $2$ (effective
$\sim 96$); $5$-epoch warmup, then cosine annealing, AMP, EMA $0.999$,
and a two-seed ensemble.

\subsection{Post-Deadline Evolution}
The continued development on the private Kaggle leaderboard after the competition deadline incrementally added the components in
Table~\ref{tab:circleid_ablation}. The largest performance gains are obtained from (i)~input of the skeleton distance-transform ($+5.1$\,pp), (ii)~clustering all test images and rejecting far-from-prototype clusters ($+6.5$\,pp), and (iii)~K-sweep tuning to $K{=}60$ with keep-$7$
($+1.8$\,pp on top of basic clustering). We also tried sub-prototype / PCA-Mahalanobis re-scoring at the same stage, which matched K-sweep tuning at $64.996\,\%$ but offered no advantage and was reverted (\cref{tab:circleid_ablation}, row~$12$). Two small calibration layers: a positive--negative prototype gate and a CV-calibrated
$7$-feature rejection scorer contribute the final $+0.17$\,pp to $\mathbf{65.166\,\%}$, above the published competition winner's
$64.801\,\%$~\cite{circleid2026}.

\begin{table}[t]
\centering
\caption{CircleID submission ablation: cumulative refinements from the
competition submission (47.02\,\%) to the final configuration (65.166\,\%).
The last row is an inductive PCA-Mahalanobis re-scoring alternative that
reaches the same score as the K-sweep with no additional gain.}
\label{tab:circleid_ablation}
\small
\setlength{\tabcolsep}{4pt}
\begin{tabular}{@{}r p{0.62\linewidth} r r@{}}
\toprule
\# & Change & Score (\%) & $\Delta$ (pp) \\
\midrule
 1 & DINOv2 + LoRA + NetVLAD + ArcFace + PCA-64 Mahalanobis (final submission) & $47.02$  & ---         \\
 2 & \textbf{+ Skeleton distance-transform input}                          & $52.1$   & $+5.1$      \\
 3 & + Two-seed ensemble                                                   & $52.1$   & $\approx 0$ \\
 4 & + Per-writer min-Mahalanobis refinement                               & $52.1$   & $\approx 0$ \\
 5 & \textbf{+ Cluster all test images ($K{=}44$), per-cluster Mahalanobis} & $58.6$  & $+6.5$      \\
 6 & \textbf{+ Keep top-$6$ clusters, reject rest as $-1$}                 & $62.3$   & $+3.7$      \\
 7 & + One writer per cluster (centroid $\to$ nearest train prototype)     & $63.2$   & $+0.9$      \\
 8 & + Per-sample gating ($T{=}0.10$)                                      & $63.2$   & $\approx 0$ \\
 9 & \textbf{+ K-sweep tuning ($K{=}60$, keep-7)}                          & $64.996$ & $+1.8$      \\
10 & + Positive--negative prototype gate                                   & $65.045$ & $+0.05$     \\
11 & + CV-calibrated rejection scorer & $65.166$ & $+0.12$ \\
\midrule
12   & PCA-Mahalanobis re-scoring (inductive alternative) & $64.996$ & --- \\
\bottomrule
\end{tabular}
\end{table}

\subsection{What Carries Over to Page-Level Data}
Of the components in Table~\ref{tab:circleid_ablation}, the representation-learning trunk (DINOv2 + LoRA, NetVLAD, and the ArcFace head,
upgraded to multi-prototype with hard-negative mining in Section~\ref{sec:method}) is the
transferable subset that carries to CVL and HWI.

The remaining components are
CircleID-specific: the skeleton-DT input (row~$2$), the cluster OOD pipeline (rows~$5$--$9$), and the two calibration layers (rows~$10$--$11$) that depend on the cluster OOD output and inherit its failure mode. The polar branch and pen-contrastive auxiliary also drop out, since CVL and HWI provide no pen labels. Section~\ref{sec:method} formalizes the transferable subset; Section~\ref{sec:discussion} gives the mechanical reason why cluster OOD fails on page-level data.

\section{Method: The Transferable Subset}\label{sec:method}
%The goal of this section is not to introduce a new architecture, but to identify the minimal subset of the CircleID pipeline that transfers reliably across datasets.
Our complete CircleID pipeline contains eight components, of which four are
generalizable (DINOv2 with LoRA, NetVLAD, MP-ArcFace, and hard-negative
mining) and four are CircleID-specific or shown not to transfer (polar
branch, factorial pen contrastive loss, skeleton distance-transform
input, cluster OOD K-sweep with keep-$N$). This decomposition is deliberate: we reduce the
eight-component CircleID pipeline to a four-component transferable subset,
discarding every part that does not transfer the move to page-level data, so the
resulting method is simpler than the pipeline it derives from. The transferable subset, with two
configuration changes (LoRA depth from
last $6$ to all $12$ blocks; ArcFace from $1$ to $2$ prototypes per
writer), is:
\[
\resizebox{\linewidth}{!}{$
\text{DINOv2}_{\text{frozen}} + \text{LoRA}_{12} \to
\text{NetVLAD}_{K=64} \to \mathbf{e} \in \mathbb{R}^{512} \to
\text{MP-ArcFace}_{M=2} + \text{hard-neg}.
$}
\]
The four kept components are detailed in Section~\ref{sec:transferable_kept};
the four dropped or replaced components are discussed in
Section~\ref{sec:dropped} (architectural) and
Section~\ref{sec:ood} (OOD rule).

\subsection{Backbone, Aggregation, Metric Head}\label{sec:transferable_kept}

\begin{figure}[htbp]
  \centering
  \includegraphics[width=\linewidth]{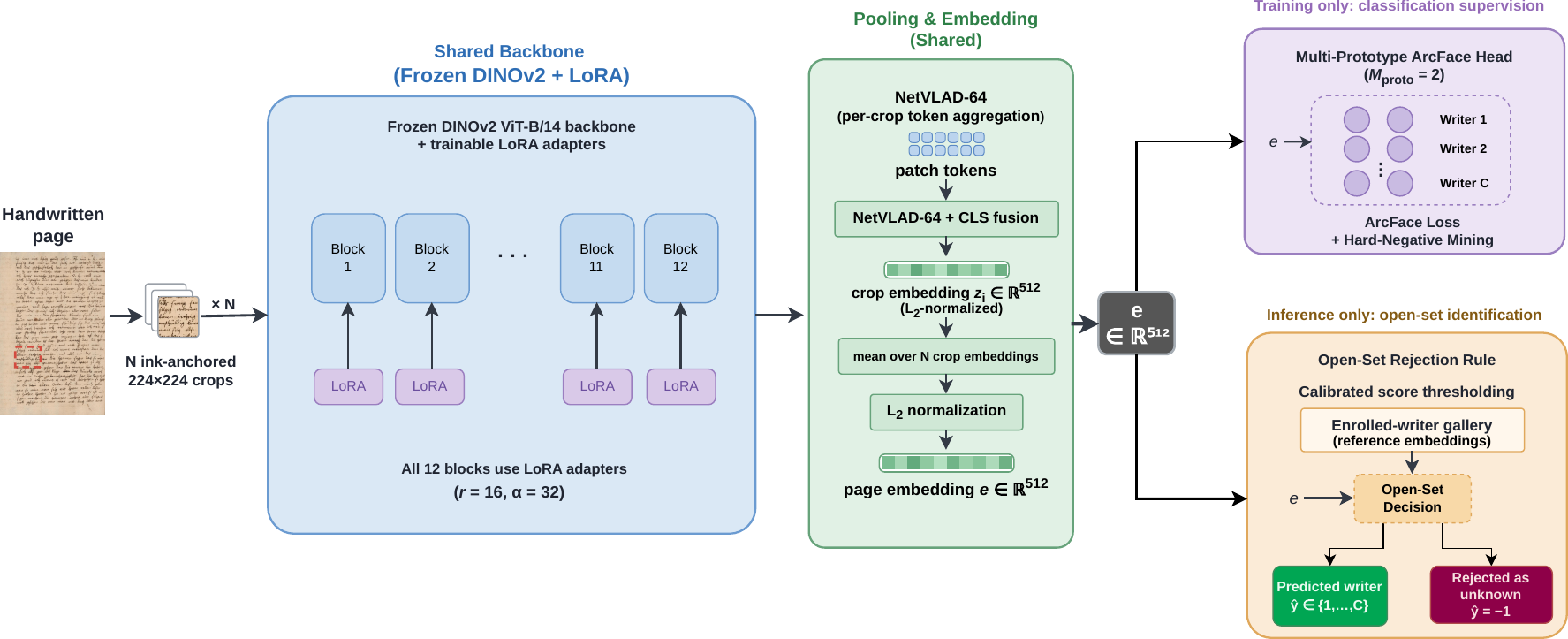}
 \caption{Transferable subset pipeline. Frozen DINOv2 with LoRA adapters
produces patch tokens per crop; NetVLAD-64 with CLS fusion gives a per-crop
embedding $\mathbf{z}_i$, mean-pooled over $N$ crops into the page embedding
$\mathbf{e}\in\mathbb{R}^{512}$. MP-ArcFace ($M_{\text{proto}}=2$) with
hard-negative mining supplies the training loss; a calibrated rejection rule
(one of three variants, Section~\ref{sec:ood}) makes the open-set decision.}
  \label{fig:pipeline}
\end{figure}

We use a DINOv2 ViT-B/14 backbone~\cite{oquab2024dinov2} kept frozen,
adapted via LoRA~\cite{hu2022lora} on QKV projections of all $12$
transformer blocks (rank $r=16$, scaling $\alpha=32$, $\sim 1.0$M
trainable parameters; gradient checkpointing enabled).
\Cref{fig:pipeline} shows the architecture. 
On HWI, restricting LoRA to the final $6$ blocks reduces
\osTop\ by approximately $1.5$\,pp compared to adapting all $12$
blocks. Performance on CVL remains largely unchanged, so we adopt
the deeper configuration to avoid dataset-specific hyperparameter
tuning. In contrast, full fine-tuning collapses to
$7\,\%$--$14\,\%$ top-$1$ accuracy due to memorization, motivating
our use of a frozen-backbone paradigm.

We aggregate the $256$ patch tokens via
NetVLAD~\cite{arandjelovic2016netvlad} with $K_{\text{VLAD}}=64$
clusters, restricted to ink-foreground tokens (threshold $0.1$). The
VLAD vector is concatenated with the CLS token, projected through a two-layer MLP (GELU, dropout 0.15) to a 512-d L2-normalized embedding e.

The embedding feeds a multi-prototype ArcFace
head~\cite{deng2019arcface} with $M_{\text{proto}}=2$ prototypes per
writer, a feature scaling factor of $s=30$, and an angular margin $m=0.3$. The cosine score to writer $w$ is
$\cos(\theta_w) = \max_k \mathbf{e}^\top \mathbf{p}_{w,k}$. The
ArcFace loss follows as:
\begin{equation}
\mathcal{L}_{\text{ArcFace}} = -\log
\frac{\exp(s\,\cos(\theta_y + m))}
     {\exp(s\,\cos(\theta_y + m)) + \sum_{w \neq y}\exp(s\,\cos\theta_w)},
\end{equation}
plus a hard-negative triplet term~\cite{schroff2015facenet} with
weight $\lambda_{\text{hn}}=0.2$ and margin $0.1$: $\mathcal{L} =
\mathcal{L}_{\text{ArcFace}} + \lambda_{\text{hn}}
\mathcal{L}_{\text{triplet}}$.

\subsection{Three Open-Set Rules}\label{sec:ood}

The backbone produces page embeddings; the open-set decision is made by one of
three rules, each tuned on the Pseudo-unknown pool of the validation set.

\paragraph{(A) Per-writer multi-prototype Mahalanobis:}
Following the classical baseline~\cite{christlein2017unsup}, each known writer is
represented by $K_{\text{sub}}\in\{2,3,4\}$ $k$-means sub-prototypes, and the OOD
score is the minimum Mahalanobis distance from $\mathbf{e}_{\text{test}}$ to any
sub-prototype under a shared Ledoit--Wolf covariance~\cite{ledoit2004}. We also
evaluate PCA reduction to $\{64,128,256\}$ dimensions and a cosine--Mahalanobis
fusion ($\beta\in\{0.3,\ldots,0.9\}$), rejecting at a validation-tuned percentile.

\paragraph{(B) CircleID-style cluster OOD $K$-sweep with keep-$N$:}
Our best CircleID rule. Agglomerative clustering (average linkage, cosine
distance) partitions the test embeddings into $K$ clusters, ranked by the maximum
cosine similarity between each centroid and any writer prototype. The top $N$
clusters are assigned to their nearest prototype and the rest rejected as $-1$; a
per-sample top1--top2 margin $T$ can override the cluster decision for confident
samples. $K$, $N$, and $T$ are tuned on the validation set.

\paragraph{(C) Joint train+test agglomerative clustering:}
Motivated by the CircleID/page structural gap (\cref{sec:discussion}), clustering
runs on the train\,$\cup$\,test union, and each test sample takes the majority
training-writer label in its cluster; clusters with no training member are
rejected as $-1$. Optional \texttt{min\_train}/\texttt{min\_share} constraints
further tighten rejection.

Each rule instantiates one of the first three rows below; the fourth ($-1$) is
the shared open-set reject:
\begin{equation}
\label{eq:decision}
\hat{y}(\mathbf{e}) =
\begin{cases}
\arg\min_w d_w(\mathbf{e}) & \text{if } s_{\text{OOD}}(\mathbf{e}) \leq \tau \quad (A),\\
\arg\max_w \cos(\mathbf{e},\mathbf{c}_w) & \text{if cluster of } \mathbf{e} \in \text{keep-}N \quad (B),\\
\text{majority train-writer} & \text{if cluster valid \& gates pass} \quad (C),\\
-1 & \text{otherwise}.
\end{cases}
\end{equation}
\noindent All three rules tune to the same validation \osTop objective (a known
page assigned its correct writer, or an unknown page rejected as $-1$): method~(A)
calibrates the percentile $\tau$, while (B) and (C) tune $\{K,N,T\}$ and
$\{K,\allowbreak\texttt{min\_train},\allowbreak\texttt{min\_share}\}$. Method~(A) is \emph{inductive},
scoring each page independently; (B) and (C) are \emph{transductive}, clustering
the test embeddings (B) or the train\,$\cup$\,test union (C), so both need the
full test set at inference, realistic for offline analysis of a fixed collection
but not per-query. Our HWI headline uses inductive~(A); the higher CVL number~(C)
is transductive.

\subsection{Components Dropped from CircleID}\label{sec:dropped}

Several components were developed explicitly for the CircleID setting.
The polar branch (\texttt{cv2.warpPolar} $\to$ $64\times256$
strip $\to$ small CNN) encodes angular stroke-width variation of a
circular trace and has no analogue for free handwriting. The
factorial-contrastive pen branch exploits CircleID's crossed
$44$-writer $\times$ $8$-pen design and requires pen labels that
CVL/HWI do not provide.

The skeleton-DT input (Otsu binarization, then \texttt{cv2.distanceTransform}, then a
3-channel tile) was the single largest input-side CircleID gain
(+5.1\,pp on the leaderboard). On CVL it
regresses \osTop\ by $18$~pp versus RGB patches; on HWI it
is approximately neutral. DINOv2's RGB pretraining is off-domain for
distance-transform statistics, and our LoRA budget cannot adapt the
earliest ViT blocks where input statistics enter.

The cluster OOD pipeline (Table~\ref{tab:circleid_ablation}, rows 5--9),
culminating in the $K$-sweep with keep-$N$ ($K{=}60$, keep-7), is the
dominant component of our top CircleID configuration: it lifts the
private-leaderboard score from $52.1\,\%$ to $64.996\,\%$.

Two small calibration layers on top (a
positive-negative prototype gate and a cross-validation-calibrated $7$-feature
rejection scorer) contribute a combined $+0.17$\,pp, reaching our
reported $65.166\,\%$. The K-sweep itself regresses both
CVL ($-11.4$~pp) and HWI ($-5.2$~pp) versus the per-dataset best;
the two calibration layers depend on the K-sweep's cluster structure
and inherit its failure mode, so they are not separately evaluated
as transfer candidates. We retain the K-sweep as benchmark method B
above; Section~\ref{sec:discussion} explains why it fails to transfer.

Outlier Exposure~\cite{hendrycks2019oe} is also dropped: our
reconstructed splits do not introduce $-1$ rows into training
(Section~\ref{sec:sample_level}), so there is no in-batch OOD signal.

\subsection{Input Pre-processing}

\begin{figure}[t]
  \centering
  \includegraphics[width=0.80\linewidth]{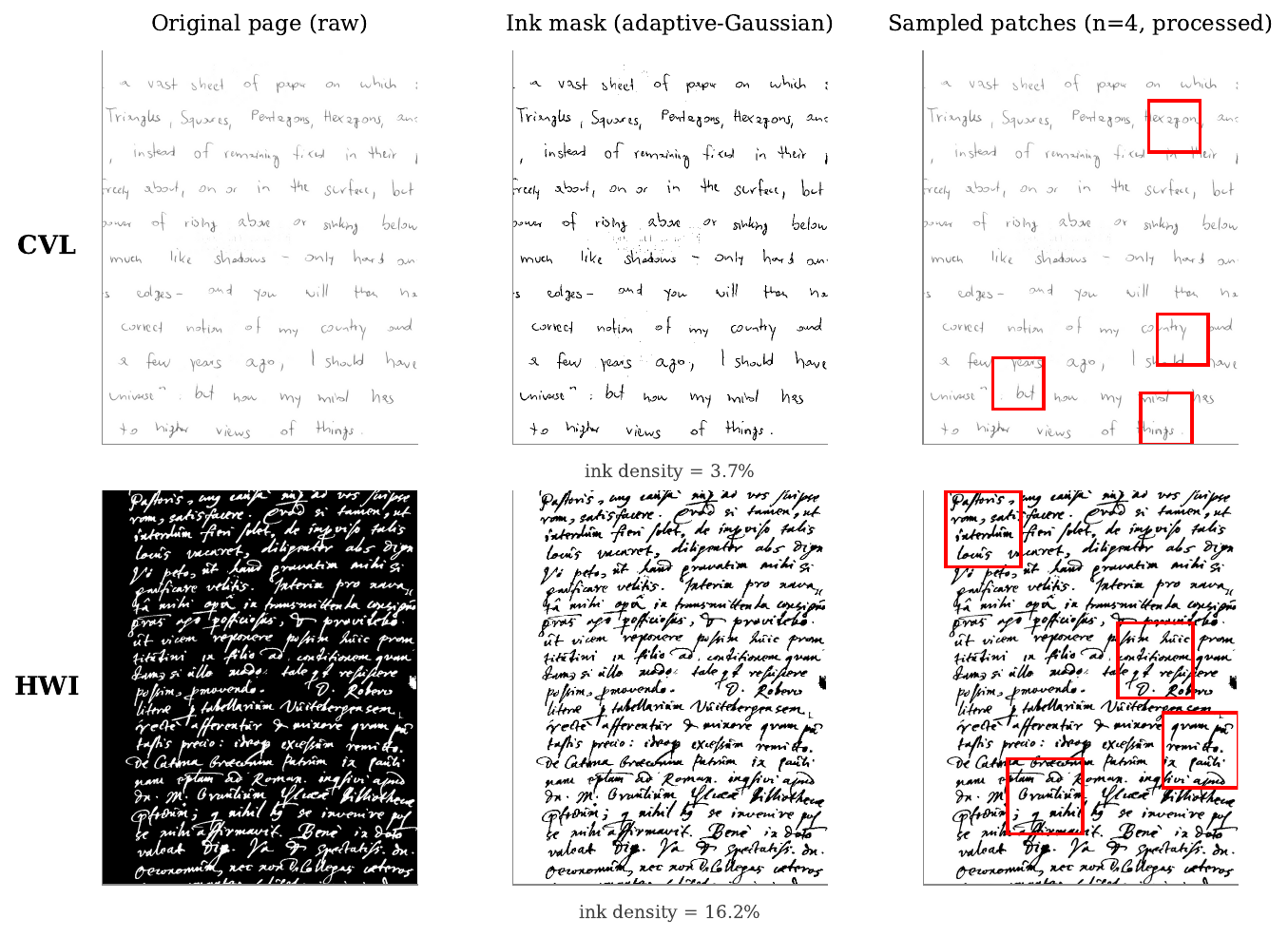}
  \caption{Ink-anchored patch sampling on the two CVL/HWI input regimes.
Each page is adaptive-Gaussian-thresholded to an ink mask (middle column),
and $224{\times}224$ patches are centered on a random ink pixel (right
column; $n=4$ shown for clarity). Page-level ink densities differ
substantially ($3.7\,\%$ on CVL, $16.2\,\%$ on HWI).}

  \label{fig:patch_sampling}
\end{figure}

CircleID samples feed the model as RGB crops at $224\times224$. For
CVL and HWI, we extract $224\times224$ patches. % per established practice~\cite{christlein2017unsup}.
Each page is
adaptive-Gaussian-thresholded to produce an ink mask; patches are
centered on a random ink pixel (minimum ink fraction $0.05$, with
$8$-retry then relaxed-threshold then center-crop fallback). HWI
auto-inverts dark-dominated pages (mean gray $<80$) since its scans
are pre-masked with light ink on black. \Cref{fig:patch_sampling}
shows the sampler on both CVL and HWI pages.

Training samples one random patch per page per epoch with a fresh
seed per epoch as augmentation. Multi-crop ($n_{\text{crops}}=2$) was
tested and reverted: it severely overfits HWI (train accuracy
$90\,\%$, validation collapses). For validation and testing, we sample 64 deterministic patches per page (seeded by \texttt{image\_id}). The 64 per-patch embeddings are mean-pooled into a single page embedding
$\bar{\mathbf{e}}_{\text{page}}$, then re-$L_2$-normalized.

We ultimately disabled data augmentation in the final configuration.
With only $3$ training pages per writer, augmentations such as
rotations of $\pm5^\circ$ and brightness/contrast jitter of
$\pm15\,\%$ consistently reduced CVL \osTop\ by approximately
$2$ percentage points. We also disabled horizontal flipping, as it
reverses the natural left-to-right directionality of cursive
handwriting.

\section{Experimental Setup}\label{sec:setup}

We train using AdamW~\cite{loshchilov2019adamw} with separate learning
rates for different components: $5\times10^{-5}$ for the LoRA layers
and $5\times10^{-4}$ for the NetVLAD and ArcFace heads, together with
a weight decay of $10^{-4}$. Training employs a $2$-epoch linear
warmup followed by cosine annealing, mixed-precision (fp16)
computation, and a batch size of $32$. An EMA model with decay
$0.999$ is enabled from epoch $5$. We train for $40$ epochs on CVL
and $50$ epochs on HWI due to its larger gallery size. Final
checkpoints are selected based on prototype AUROC on the validation
set.

All experiments run on a single consumer-grade 8\,GB GPU (NVIDIA RTX~5060); fp16
and gradient checkpointing fit the $224\times224$ inputs at batch size~32.\footnote{Split CSVs, generation scripts, and training code are available at
\url{https://github.com/raihansaa/open-set-writer-id}.}

For each dataset we compare the vanilla baseline (LoRA-6, single-prototype
ArcFace, per-writer Mahalanobis) against the transferable subset under each of
the three rules~(A)--(C) of \cref{sec:ood}.

\section{Results}\label{sec:results}

\begin{figure}[t]
  \centering
 \includegraphics[width=\linewidth]{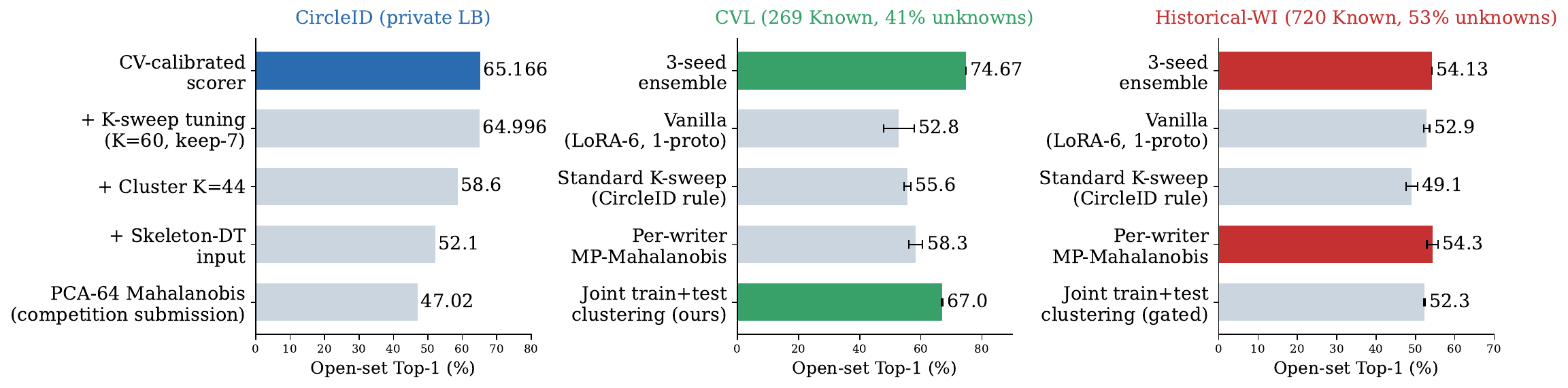}
  \caption{Open-set top-$1$ across the three datasets. CircleID panel:
cumulative ablation from the competition submission ($47.02\,\%$) to
our headline $65.166\,\%$ on the private leaderboard. CVL and HWI panels:
four OOD configurations as three-seed mean $\pm$ std bars, per-dataset
best highlighted.}
  \label{fig:bars}
\end{figure}

We now address the central transfer question: which components of the CircleID pipeline retain their value on CVL and HWI? 
\Cref{fig:bars} visualizes the \osTop for the CircleID, CVL and HWI datasets. 

On CVL, joint train+test clustering reaches $67.0 \pm 0.2\,\%$, a
clear lead over per-writer MP-Mahalanobis ($+8.7$\,pp) and over the
Standard K-sweep ($+11.4$\,pp). The three-seed ensemble pushes the
headline to $74.67\,\%$. On HWI the ranking flips: classical per-writer
MP-Mahalanobis tops at $54.3 \pm 1.4\,\%$, with K-sweep $5.2$\,pp behind
and joint clustering second-worst even with cluster-purity gates.
Note that without the gates, joint clustering collapses to $27.8\,\%$ on HWI.
%; we report this in prose rather than \Cref{tab:main_results} because the failure mode would dominate the figure.

The Standard K-sweep is below the per-dataset best on both transfer datasets and
collapses to 24.7\,\% and 6.4\,\% Known-Top1, yet on CircleID the same rule
drove the largest gain, an asymmetry we treat in Section~\ref{sec:discussion}.

\begin{table}[t]
\centering
\caption{Per-dataset results, three-seed mean $\pm$ std; best OOD method per dataset in bold, bottom row of each block is the ensemble headline. Methods A--C share the (LoRA-12, MP-ArcFace) embedding and differ only in the decision rule, so their AUROC is identical; the vanilla baseline uses a different (LoRA-6, 1-proto) embedding.}

\label{tab:main_results}
\small
\setlength{\tabcolsep}{3pt}
\resizebox{\linewidth}{!}{%
\begin{tabular}{@{}llccc@{}}
\toprule
Dataset & Method & \osTop (\,\%) & \knownTop (\,\%) & AUROC (\,\%) \\
\midrule
CVL     & Vanilla baseline (LoRA-6, 1-proto, Maha)              & $52.8 \pm 5.0$ & $65.7 \pm 6.5$ & $83.2 \pm 1.7$ \\
        & Standard K-sweep (method B)                           & $55.6 \pm 1.1$ & $24.7 \pm 1.9$ & $85.3 \pm 1.0$ \\
        & Per-writer MP-Mahalanobis (method A)                  & $58.3 \pm 2.3$ & $69.0 \pm 2.6$ & $85.3 \pm 1.0$ \\
        & \textbf{Joint train+test clustering (method C)} & $\mathbf{67.0 \pm 0.2}$ & $56.8 \pm 1.0$ & $85.3 \pm 1.0$ \\
        & Three-seed ensemble (method C)                         & $74.67$ & $63.20$ & $85.3$ \\
\midrule
HWI & Vanilla baseline (LoRA-6, 1-proto, Maha)              & $52.9 \pm 0.7$ & $14.1 \pm 2.3$ & $58.2 \pm 1.0$ \\
        & Standard K-sweep (method B)                           & $49.1 \pm 1.4$ & $6.4 \pm 0.2$  & $57.3 \pm 1.9$ \\
        & \textbf{Per-writer MP-Mahalanobis (method A)}         & $\mathbf{54.3 \pm 1.4}$ & $14.3 \pm 1.7$ & $57.3 \pm 1.9$ \\
        & Joint train+test clustering, gated (method C)         & $52.3 \pm 0.1$ & $4.6 \pm 1.5$  & $57.3 \pm 1.9$ \\
        & Three-seed ensemble (method A)                         & $54.13$ & $13.06$ & $57.3$ \\
\bottomrule
\end{tabular}%
}
\end{table}
\Cref{tab:main_results} additionally reports the \knownTop{} and \textsc{AUROC} values.
Every method on HWI returns a \knownTop\ between $4.6\,\%$ and
$14.3\,\%$ while the best CVL Known-Top1 reaches $69\,\%$. This is structural rather than
methodological: HWI has $2.7\times$ more writers, $\sim 4\times$
greater intra-writer embedding distance, $2.6\times$ more text
components per page with strokes $\sim 30\,\%$ thinner, and broader
script variety. This is further discussed in \cref{sec:discussion}.

\subsection{Architectural Ablation}

Two configuration choices differ between our CircleID submission and
the transferable subset: LoRA depth (last $6 \to$ all $12$) and
ArcFace head ($1 \to 2$ prototypes/writer with hard-negative mining).
With method A fixed, the LoRA-6, 1-proto baseline yields CVL
$52.8\pm 5.0\,\%$ and HWI $52.9\pm 0.7\,\%$; switching to LoRA-12 with
MP-ArcFace ($M{=}2$) and hard-negative mining yields CVL $58.3\pm 2.3\,\%$
and HWI $54.3\pm 1.4\,\%$, a $\Delta$ of $+5.5$~pp on CVL and $+1.4$~pp on
HWI. The larger CVL gain is consistent with its three training pages per
writer providing more intra-class signal for the multi-prototype head,
while the deeper LoRA adaptation primarily benefits HWI's larger,
higher-variance gallery.

\subsection{Training-Time Decisions That Did Not Transfer}

\Cref{tab:neg_transfer} reports design choices borrowed from the
CircleID pipeline and reverted on CVL/HWI.

\begin{table}[!htb]
\centering

\caption{Training-time choices from the CircleID pipeline tested on
CVL/HWI. Deltas vs.\ per-dataset best of \Cref{tab:main_results}; all negative, none
retained. K-Top1 = Known-Top1.}

\label{tab:neg_transfer}
\small
\setlength{\tabcolsep}{5pt}
\begin{tabular}{@{}l l l l@{}}
\toprule
Change & Rationale on CircleID & $\Delta$ CVL & $\Delta$ HWI \\
\midrule
Skeleton-DT input        & $+5.1$ pp on CircleID & $-18$ pp     & $\approx 0$ \\
DINOv2 ViT-L backbone     & Higher capacity       & $-4$ pp      & not tested \\
PK batch sampler          & Stable ArcFace grads  & not tested   & $-4$ to $-7$ pp K-Top1 \\
Multi-crop ($n_c{=}2$)    & More views per page   & no lift      & severe overfit \\
Augmentation              & Standard practice     & $-2$ pp      & not tested \\
Patch zoom 2.0            & Magnify stroke detail & not tested   & $-6$ pp K-Top1 \\
Horizontal-flip TTA       & Standard test aug     & $-5.7$ pp    & $\approx 0$ \\
\bottomrule
\end{tabular}
\end{table}

Three observations stand out. First, the skeleton-DT input, the
single largest input-side CircleID win, is the single largest regression on
CVL ($-18$~pp). Second, the PK writer-stratified batch sampler that
stabilized ArcFace on CircleID's $44$-writer dense gallery hurts
HWI's $720$-writer sparse gallery, because $P \times K$ no longer
covers enough writer diversity per batch. Third, flip TTA regresses
CVL by $5.7$~pp because cursive text is directional; mirroring breaks the left-to-right letter flow the model has learned.

\section{Discussion}\label{sec:discussion}

The central finding of this paper is that successful cross-dataset transfer depends less on the representation than on the assumptions made by the open-set rejection mechanism.
The architectural
backbone transfers cleanly, but the CircleID-specific machinery does
not. The four-component subset (DINOv2 with LoRA, NetVLAD, multi-prototype ArcFace, and hard-negative mining) carries from CircleID through CVL to HWI without any component being discarded. We adjusted two configuration knobs (LoRA depth, ArcFace prototypes), but those are configuration choices, not architectural ones.

The cluster OOD K-sweep rule is the part that does not survive the
move from circles to pages. The reason for this is structural. On
CircleID, each writer in the test set contributes hundreds of circles.
Agglomerative clustering recovers writer identity well because each
writer is a dense cloud in embedding space, easy to find and easy to
label. CVL and HWI are different by construction. Under our open-set
protocol, each Known writer contributes exactly one page to the test
set. Clustering the test set alone provides little writer-level structure. A Known
writer is a single point and cannot form a cluster, and Unknown
writers (the only writers with multiple test pages each) drive
whatever cluster geometry emerges.

That diagnosis also explains the asymmetric behavior of our joint
train+test extension. On CVL, pooling the three training pages per
Known writer into the clustering step adds enough density per identity
that writer-anchored clusters do form, and the rule improves to $67.0\,\%$.
On HWI, the same trick fails ungated: with unknowns making up
$53\,\%$ of test pages, they outnumber any single Known writer by such
a margin that they form their own dense clusters which then absorb
passing Known pages by chance. Cluster-purity gates recover most of
the damage but not all, and per-writer Mahalanobis remains
the more reliable choice.

\Cref{tab:hwi_structural} lays out the structural differences
between CVL and HWI that drive HWI's \knownTop\ ceiling. The HWI \knownTop\ ceiling we hit (around $14\,\%$) is
therefore partly a property of the data, not of any one method.

\begin{table}[t]
\centering
\caption{Structural properties that explain HWI's \knownTop\ ceiling.
Within-writer cosine is computed on our unified-config page embeddings
(LoRA-$12$, MP-$\text{ArcFace}_{M=2}$, hard-negative mining); components
per page, stroke width (median $2\times$ distance-transform per
component), and ink density (averaged over sampled patches, unlike the
single-page values in Fig.~\ref{fig:patch_sampling}) are image
statistics.}

\label{tab:hwi_structural}
\small
\begin{tabular}{@{}lccp{4.2cm}@{}}
\toprule
Property & CVL & HWI & Implication \\
\midrule
\# Writers (Known)               & $269$        & $720$    & $2.7\times$ more classes \\
Train pages / writer             & $3$          & $3$      & Same data scarcity \\
Test pages / writer (Known)      & $1$          & $1$      & Single-page queries \\
Unknown ratio in test (pages)    & $41\,\%$       & $53\,\%$   & High unknown share for both \\
Within-writer cosine             & $0.97$       & $0.88$   & $\sim 4\times$ further apart ($1-\cos$) \\
Patch ink density                & $6.5\,\%$      & $12.1\,\%$ & HWI patches $\sim 1.9\times$ denser \\
Components per page              & $414$        & $1{,}093$& HWI $2.6\times$ more text components \\
Median stroke width              & $7.8$~px     & $5.6$~px & HWI strokes $\sim 30\,\%$ thinner \\
Script variety                   & Modern Latin & Multi-script & Intrinsic intra-class variance \\
\bottomrule
\end{tabular}
\end{table}

%Open-set performance responds to the OOD rule through \osTop while AUROC reflects the embedding's separability rather than the rule and is therefore unchanged across rules A–C. The within-writer matching problem remains bounded by the script-and-era variance baked into the dataset. Breaking that ceiling probably needs a backbone pretrained on documents rather than natural images.
\osTop reflects the choice of OOD rule, whereas AUROC reflects embedding separability and therefore remains unchanged across rules A--C. The within-writer matching ceiling is instead limited by script and era variation, suggesting that further gains require document-pretrained rather than natural-image backbones.

The contribution claimed here is on CVL and
HWI while CircleID is included as the methodological anchor that prompted
the rest of the work, and our $65.166\,\%$ private leaderboard
configuration combines CircleID-specific choices that do not transfer
(Section~\ref{sec:results}). Our open-set evaluation also depends on
a calibration set of held-out writers (the Pseudo-unknown pool),
convenient when we control the data split but not always available
in practice; a method that calibrates rejection thresholds without
a held-out OOD pool would be an important extension.

\section{Conclusion}\label{sec:conclusion}
% =====================================================================

In this work, we proposed a CircleID writer-identification pipeline based on DINOv2, LoRA, multi-prototype ArcFace, and cluster-level open-set rejection. Our pipeline reaches 65.166\,\% top-1 accuracy in a post-competition evaluation on the private leaderboard, surpassing the published winning score.
We then studied how much of this pipeline is transferable when the input changes from isolated circles to handwritten pages.
%We studied how much of a pipeline designed for hand-drawn circles still transfers when the input becomes a handwritten page by splitting the CircleID pipeline into a
We split our CircleID pipeline into a transferable subset (DINOv2 with LoRA, NetVLAD,
multi-prototype ArcFace, and hard-negative mining) and four
non-transferable components, then rebuilt CircleID's three-group
open-set protocol on CVL and HWI. The transferable subset reaches open-set top-$1$ of
$74.67\,\%$ on CVL (joint train+test clustering OOD, three-seed
ensemble) and $54.13\,\%$ on HWI (multi-prototype Mahalanobis,
three-seed ensemble). The cluster OOD K-sweep that drove our top
CircleID score regresses both targets ($-11.4$~pp on CVL, $-5.2$~pp on
HWI); the reason is mechanical rather than methodological, since
cluster OOD needs a density of test samples per writer that
page-level datasets do not provide. Four next steps stand out: a calibration scheme that does not
depend on a held-out Pseudo-unknown pool; an extension of joint
train+test clustering to high-unknown regimes; backbones pretrained
on document images to test the HWI ceiling; and patch-level
cluster OOD on the raw $64$-per-page patch embeddings.

% \paragraph{Reproducibility.}
% Seeds: $\{42, 137\}$ on CircleID, $\{42, 137, 7\}$ on CVL and
% Historical-WI; The CVL/HWI writer partitions use \texttt{random\_seed=0}; OOD hyperparameters val-tuned per dataset.
% Trained on a single consumer GPU (NVIDIA RTX~5060, $8$~GB).
% Datasets: CircleID via Kaggle (ICDAR 2026 competition); CVL via
% Zenodo DOI \texttt{10.5281/zenodo.1492267}; Historical-WI via Zenodo DOI
% \texttt{10.5281/zenodo.1324999}. Split CSVs, generation scripts,
% training code, and trained model checkpoints will be released upon acceptance.

\bibliographystyle{splncs04}
\bibliography{references}

@inproceedings{bendale2016openmax,
  title={Towards open set deep networks},
  author={Bendale, Abhijit and Boult, Terrance E.},
  booktitle={CVPR},
  pages={1563--1572},
  year={2016}
}

@inproceedings{christlein2017unsup,
  title={Unsupervised feature learning for writer identification and writer retrieval},
  author={Christlein, Vincent and Gropp, Martin and Fiel, Stefan and Maier, Andreas},
  booktitle={ICDAR},
  pages={991--997},
  year={2017},
  organization={IEEE}
}

@inproceedings{deng2019arcface,
  title={{ArcFace}: Additive angular margin loss for deep face recognition},
  author={Deng, Jiankang and Guo, Jia and Xue, Niannan and Zafeiriou, Stefanos},
  booktitle={CVPR},
  pages={4690--4699},
  year={2019}
}

@inproceedings{hwi2017,
  title={{ICDAR2017} Competition on Historical Document Writer Identification ({Historical-WI})},
  author={Fiel, Stefan and Kleber, Florian and Diem, Markus and Christlein, Vincent and Louloudis, Georgios and Stamatopoulos, Nikolaos and Gatos, Basilis},
  booktitle={ICDAR},
  pages={1377--1382},
  year={2017},
  organization={IEEE}
}

@misc{circleid2026,
      title={{ICDAR} 2026 Competition on Writer Identification and Pen Classification from Hand-Drawn Circles}, 
      author={Thomas Gorges and Janne van der Loop and Lukas Hüttner and Linda-Sophie Schneider and Fei Wu and Mathias Seuret and Vincent Christlein},
      year={2026},
      eprint={2605.07816},
      archivePrefix={arXiv},
      primaryClass={cs.CV},
      url={https://arxiv.org/abs/2605.07816}, 
}

@inproceedings{hendrycks2019oe,
  title={Deep Anomaly Detection with Outlier Exposure},
  author={Hendrycks, Dan and Mazeika, Mantas and Dietterich, Thomas},
  booktitle={ICLR},
  year={2019}
}

@inproceedings{hu2022lora,
  title={{LoRA}: Low-Rank Adaptation of Large Language Models},
  author={Hu, Edward J. and Shen, Yelong and Wallis, Phillip and Allen-Zhu, Zeyuan and Li, Yuanzhi and Wang, Shean and Wang, Lu and Chen, Weizhu},
  booktitle={ICLR},
  year={2022}
}

@article{ledoit2004,
  title={A well-conditioned estimator for large-dimensional covariance matrices},
  author={Ledoit, Olivier and Wolf, Michael},
  journal={Journal of multivariate analysis},
  volume={88},
  number={2},
  pages={365--411},
  year={2004},
  publisher={Elsevier}
}

@inproceedings{loshchilov2019adamw,
  title={Decoupled Weight Decay Regularization},
  author={Loshchilov, Ilya and Hutter, Frank},
  booktitle={ICLR},
  year={2019}
}

@article{scheirer2013openset,
  title={Toward open set recognition},
  author={Scheirer, Walter J. and de Rezende Rocha, Anderson and Sapkota, Archana and Boult, Terrance E.},
  journal={IEEE transactions on pattern analysis and machine intelligence},
  volume={35},
  number={7},
  pages={1757--1772},
  year={2013},
  publisher={IEEE}
}

@inproceedings{schroff2015facenet,
  title={Facenet: A unified embedding for face recognition and clustering},
  author={Schroff, Florian and Kalenichenko, Dmitry and Philbin, James},
  booktitle={CVPR},
  pages={815--823},
  year={2015}
}

@InProceedings{fiel2013fisher,
  author    = {Fiel, Stefan and Sablatnig, Robert},
  title     = {Writer Identification and Writer Retrieval Using the Fisher Vector on Visual Vocabularies},
  booktitle = {ICDAR},
  pages     = {545--549},
  year      = {2013},
  publisher = {IEEE}
}

@Article{christlein2017gmm,
  author  = {Christlein, Vincent and Bernecker, David and H{\"o}nig, Florian and Maier, Andreas and Angelopoulou, Elli},
  title   = {Writer Identification Using {GMM} Supervectors and Exemplar-{SVM}s},
  journal = {Pattern Recognition},
  volume  = {63},
  pages   = {258--267},
  year    = {2017}
}

@InProceedings{cvl2013,
  author    = {Kleber, Florian and Fiel, Stefan and Diem, Markus and Sablatnig, Robert},
  title     = {{CVL}-DataBase: An Off-Line Database for Writer Retrieval, Writer Identification and Word Spotting},
  booktitle = {ICDAR},
  pages     = {560--564},
  year      = {2013},
  publisher = {IEEE}
}

@InProceedings{fiel2015cnn,
  author    = {Fiel, Stefan and Sablatnig, Robert},
  title     = {Writer Identification and Retrieval Using a Convolutional Neural Network},
  booktitle = {Computer Analysis of Images and Patterns},
  pages     = {26--37},
  year      = {2015},
  publisher = {Springer}
}

@InProceedings{christlein2018encoding,
  author    = {Christlein, Vincent and Maier, Andreas},
  title     = {Encoding {CNN} Activations for Writer Recognition},
  booktitle = {2018 13th IAPR International Workshop on Document Analysis Systems (DAS)},
  pages     = {169--174},
  year      = {2018},
  publisher = {IEEE}
}

@InProceedings{arandjelovic2016netvlad,
  author    = {Arandjelovi{\'c}, Relja and Gronat, Petr and Torii, Akihiko and Pajdla, Tom{\'a}s and Sivic, Josef},
  title     = {{NetVLAD}: {CNN} Architecture for Weakly Supervised Place Recognition},
  booktitle = {CVPR},
  pages     = {5297--5307},
  year      = {2016},
  publisher = {IEEE}
}

@Article{rasoulzadeh2022netvlad,
  author  = {Rasoulzadeh, Shervin and BabaAli, Bagher},
  title   = {Writer Identification and Writer Retrieval Based on {NetVLAD} with Re-ranking},
  journal = {IET Biometrics},
  volume  = {11},
  number  = {1},
  pages   = {10--22},
  year    = {2022}
}

@InProceedings{ngo2021avlad,
  author    = {Ngo, Trung Tan and Nguyen, Hung Tuan and Nakagawa, Masaki},
  title     = {{A-VLAD}: An End-to-End Attention-Based Neural Network for Writer Identification in Historical Documents},
  booktitle = {ICDAR},
  pages     = {396--409},
  year      = {2021},
  publisher = {Springer}
}

@Article{mattick2024aggregators,
  author  = {Mattick, Alexander and Mayr, Martin and Seuret, Mathias and Kordon, Florian and Wu, Fei and Christlein, Vincent},
  title   = {Evaluating Learned Feature Aggregators for Writer Retrieval},
  journal = {International Journal on Document Analysis and Recognition},
  volume  = {27},
  number  = {3},
  pages   = {265--274},
  year    = {2024}
}

@InProceedings{peer2022netmvlad,
  author    = {Peer, Marco and Kleber, Florian and Sablatnig, Robert},
  title     = {Writer Retrieval Using Compact Convolutional Transformers and {NetMVLAD}},
  booktitle = {ICPR},
  pages     = {1571--1578},
  year      = {2022},
  publisher = {IEEE}
}

@InProceedings{peer2023featuremixing,
  author    = {Peer, Marco and Sablatnig, Robert},
  title     = {Feature Mixing for Writer Retrieval and Identification on Papyri Fragments},
  booktitle = {7th International Workshop on Historical Document Imaging and Processing},
  pages     = {31--36},
  year      = {2023},
  publisher = {ACM}
}

@InProceedings{peer2024kairacters,
  author    = {Peer, Marco and Sablatnig, Robert and Serbaeva, Olga and Marthot-Santaniello, Isabelle},
  title     = {{KaiRacters}: Character-Level-Based Writer Retrieval for {Greek} Papyri},
  booktitle = {Pattern Recognition. ICPR 2024},
  editor    = {Antonacopoulos, Apostolos and Chaudhuri, Subhasis and Chellappa, Rama and Liu, Cheng-Lin and Bhattacharya, Saumik and Pal, Umapada},
  series    = {Lecture Notes in Computer Science},
  volume    = {15319},
  pages     = {73--88},
  publisher = {Springer},
  address   = {Cham},
  year      = {2025},
}

@article{oquab2024dinov2,
  author  = {Oquab, Maxime and Darcet, Timoth{\'e}e and Moutakanni, Th{\'e}o and Vo, Huy and Szafraniec, Marc and Khalidov, Vasil and Fernandez, Pierre and Haziza, Daniel and Massa, Francisco and El-Nouby, Alaaeldin and Assran, Mahmoud and Ballas, Nicolas and Galuba, Wojciech and Howes, Russell and Huang, Po-Yao and Li, Shang-Wen and Misra, Ishan and Rabbat, Michael and Sharma, Vasu and Synnaeve, Gabriel and Xu, Hu and J{\'e}gou, Herv{\'e} and Mairal, Julien and Labatut, Patrick and Joulin, Armand and Bojanowski, Piotr},
  title   = {{DINOv2}: Learning Robust Visual Features without Supervision},
  journal = {Transactions on Machine Learning Research},
  year    = {2024},
}

@InProceedings{peer2022selfsupervised,
  author    = {Peer, Marco and Kleber, Florian and Sablatnig, Robert},
  title     = {Self-Supervised Vision Transformers with Data Augmentation Strategies Using Morphological Operations for Writer Retrieval},
  booktitle = {Frontiers in Handwriting Recognition},
  series    = {Lecture Notes in Computer Science},
  volume    = {13639},
  pages     = {122--136},
  year      = {2022},
  publisher = {Springer}
}

@InProceedings{raven2024ssvit,
  author    = {Raven, Tim and Matei, Arthur and Fink, Gernot A.},
  title     = {Self-Supervised Vision Transformers for Writer Retrieval},
  booktitle = {ICDAR},
  pages     = {380--396},
  year      = {2024},
  publisher = {Springer},
}

@InProceedings{peer2024saghog,
  author    = {Peer, Marco and Kleber, Florian and Sablatnig, Robert},
  title     = {{SAGHOG}: Self-Supervised Autoencoder for Generating {HOG} Features for Writer Retrieval},
  booktitle = {ICDAR},
  pages     = {121--138},
  year      = {2024},
  publisher = {Springer}
}

@INPROCEEDINGS{Fecker2014,
  author={Fecker, Daniel and Asi, Abedelkadir and Pantke, Werner and Märgner, Volker and El-Sana, Jihad and Fingscheidt, Tim},
  booktitle={ICFHR}, 
  title={Document Writer Analysis with Rejection for Historical Arabic Manuscripts}, 
  year={2014},
  pages={743-748},
  ISSN={2167-6445},
  month={Sep.},}

@InProceedings{raven26,
author="Raven, Tim
and Christlein, Vincent
and Fink, Gernot A.",
editor="Yin, Xu-Cheng
and Karatzas, Dimosthenis
and Lopresti, Daniel",
title="Interpretable Writer Recognition via Vectors of Locally Aggregated Characters",
booktitle="ICDAR",
year="2026",
publisher="Springer Nature Switzerland",
address="Cham",
pages="429--445",
isbn="978-3-032-04627-7"
}

\end{document}